\documentclass{article}

\usepackage{microtype}
\usepackage{graphicx}
\usepackage{booktabs}
\usepackage{arydshln}
\usepackage{amsmath}
\usepackage{amssymb}
\usepackage[hidelinks]{hyperref}

\usepackage[preprint]{icml2027}

\graphicspath{{figures/}}
\newif\ifartifactpreprint
\artifactpreprinttrue
\icmltitlerunning{Auditable Metric-Blind 3D Program Repair}

\begin{document}

\twocolumn[
\icmltitle{Auditable Metric-Blind 3D Program Repair: Evaluator Leakage and Abstention Fragility under Group-Relative RL}
  \begin{icmlauthorlist}
    \icmlauthor{Zezheng Qin}{ind}
  \end{icmlauthorlist}
  \icmlaffiliation{ind}{Independent Researcher}
  \icmlcorrespondingauthor{Zezheng Qin}{zezheng.chin@gmail.com}
  \icmlkeywords{3D program repair, tool-use agents, metric-blind evaluation, evaluator leakage, group-relative RL, abstention fragility}
  \vskip 0.3in
]
\printAffiliationsAndNotice{}

\begin{abstract}
In an archived oracle harness, all 254 supervised and reinforcement-learning artifacts exposed reference metric fields in tool observations. An Auditable Metric-Blind protocol limits a 4.5B vision-language policy to target/candidate renders, GeoFunc code, and self-contained diagnostics; hidden geometry and reference metrics remain offline. A counterfactual metric-swap contract test replays a fixed four-action trace on one synthetic task under two hidden-audit fixtures. It verifies byte-identical model-visible tool histories and matching environment-status records, while confirming that post-termination reference audits differ as intended. Tool-use supervised fine-tuning repairs 89/100 held-out defects and leaves 20/20 clean inputs unchanged. In one clean-last zero-KL run, defect repair reaches 90/100, yet explicit no-change exhibits Early Negative-Advantage Update (three defect-task occurrences at step 1 receive negative advantages), Action Sampling Disappearance (absent in steps 2--80 and all 80 clean-phase rollouts), and Zero-Advantage Recovery Lockout (18/20 clean steps yield zero advantage and no update). Joint 4:1 interleaving with dual-adapter KL is associated with 20/20 held-out and 29/30 external clean no-change at 85/100 defect repair. All fine-tuned policies repair 0/62 external Natural-Fail; clean retention alone hides unnecessary edit attempts---the clean-last policy selects edit actions on all 20 held-out clean tasks, records zero accepted no-change, and still passes 20/20, with only four patches actually changing code and all four worsening Chamfer---establishing evaluator isolation and action-level abstention as distinct audit targets.
\end{abstract}

\section{Introduction}
\label{sec:intro}

Programmatic 3D generation represents geometry as executable code. Code-Any-Shape, MeshCoder, and CAD-Coder recover editable programs from images, point clouds, or text \cite{zheng2026codeanyshape,dai2025meshcoder,guan2025cadcoder}; repair agents edit faulty candidates toward a target while preserving executable structure \cite{wu2026itercad,chen2025cadreview,jiang2026seefixbench}; ReAct, Self-Debug, and SWE-agent show that acting loops, execution feedback, and interfaces shape behavior \cite{yao2023react,chen2023selfdebug,yang2024sweagent}.

This paper studies what the evaluator communicates to a repair agent: returning reference Chamfer, threshold success, F-score, or silhouette IoU turns repair into metric-guided search, so scores reflect hidden-target access as well as visual-geometric reasoning. Operationally, evaluator leakage denotes reference-derived metrics entering the policy's online tool-observation channel. In an archived harness, all 254 SFT and GRPO artifacts exposed these fields; the Metric-Blind contract moves target comparisons offline while keeping retrospective rewards and audits post-episode (archived oracle runs are summarized separately in Appendix~\ref{app:oracle}).

This paper makes three contributions. \textbf{(1) Evaluator audit and Metric-Blind protocol.} It documents the archived exposure channel and specifies an auditable observation contract with a counterfactual metric-swap contract test on fixed tool-call traces. \textbf{(2) Selective-intervention evaluation.} It separates defect repair, clean retention, explicit no-change abstention, and post-edit Chamfer change on held-out tasks and a model-relative external failure slice, exposing behavior a single success rate hides. \textbf{(3) Action-level GRPO dynamics.} In one clean-last run, it traces no-change generation and acceptance, zero-advantage clean updates, and backpropagated versus diagnostic KL. A joint interleaving-and-KL variant preserves explicit abstention on 20/20 held-out and 29/30 external clean tasks under this training regime. Together, these contributions provide an auditable evaluation contract and an action-level analysis of how explicit no-change behavior emerges, disappears, and is maintained under group-relative 3D program repair.

\section{Related Work}
\label{sec:related}

\paragraph{Evaluation feedback.}
ReAct, Self-Debug, and SWE-agent show that acting loops, execution feedback, and interfaces shape behavior \cite{yao2023react,chen2023selfdebug,yang2024sweagent}; the tool interface is an evaluation surface. SeeFixBench defines 900 reference--candidate program pairs in a 600/120/180 split \cite{jiang2026seefixbench}. Its Split reports 58 exposed injected validation cases (14 quarantined, 44 in the main repair study) as $\Delta$Success versus token cost. Appendix~D.3 uses OpenHands with Qwen3.8-Flash on the 44 clean counterparts over three repeats: both fine-tuned 2B verifiers stop 132/132 attempts per verifier before any generator edit, across three conditions (396 total).

SeeFixBench is particularly close: it holds initial renderings fixed while varying feedback, including no feedback, pixel differences, zero-shot/fine-tuned verifiers, and ground-truth verdicts. This study addresses a narrower, different integrity question: whether reference-derived numerical metrics enter the online tool-observation channel of a repair policy, and how explicit no-change behaves under group-relative training.

\paragraph{3D repair agents.}
Code-Any-Shape, MeshCoder, and CAD-Coder generate editable programs from images, point clouds, and text, respectively \cite{zheng2026codeanyshape,dai2025meshcoder,guan2025cadcoder}; IterCAD and CADReview address iterative repair and error correction \cite{wu2026itercad,chen2025cadreview}. Tool-using systems include Code4Scene, HoloCode, Mathes, VETR, VIGA, and AmodalMate \cite{ye2026code4scene,chen2026holocode,wan2026mathes,ma2026vetr,yin2026viga,fan2026amodalmate}; related benchmarks include BlenderGym, BlenderWorld, BenchCAD, CADBench, and code-based 2D generation \cite{gu2025blendergym,fang2026blenderworld,zhang2026benchcad,doris2026cadbench,wang2026codeimagegen}. These works establish representations, tool harnesses, and benchmarks; this paper studies how evaluator-visible feedback and explicit no-change shape metric-blind 3D repair.

\paragraph{Abstention and RLVR.}
Abstention spans three levels. Answer-level refusal declines unanswerable questions; AbstentionBench shows reasoning LLMs often fail it \cite{kirichenko2025abstentionbench}. Agent-level abstention concerns stopping action: AgentAbstain credits explicit refusal or clarification on paired should-act/should-abstain tasks only without critical actions \cite{liu2026agentabstain}; FixedBench studies coding agents on stale bug reports with already-applied fixes and interventions including reproduce-before-patching; abstention-oriented prompting reduces unnecessary edits but can cause over-abstention on partial fixes \cite{gloaguen2026fixedbench}; Agentic Abstention studies stopping tool calls and proposes CONVOLVE context engineering \cite{luo2026agenticabstention}. These constructs address refusal, stopping, or unnecessary edits. Explicit no-change in a repair protocol is a distinct target, termed \emph{action-level abstention}: selecting no-change on a clean input, with clean retention scored separately from the action rate.

Group-relative policy optimization compares sampled outcomes within a prompt group \cite{shao2024deepseekmath}; DAPO studies RLVR design and clipping \cite{yu2025dapo}. TIAR already uses GRPO for answer-level abstention via ternary rewards and group-statistic advantage reweighting \cite{pan2026tiar}. Zero-variance groups are addressed differently: RL-ZVP uses entropy-guided advantage shaping, while Prism-GRPO adds trajectory-level execution quality to recover informative within-group differences \cite{le2026rlzvp,deng2027prismgrpo}; ThinkPrior reduces silent groups through external difficulty-based prompt selection, whereas Selective Rollout terminates predictably uninformative groups early to reduce rollout cost \cite{sha2026thinkprior,zhai2026selectiverollout}. On Qwen2.5-7B ALFWorld, Selective Rollout reports across four seeds an average 10.7\% wall-clock reduction (bootstrap 95\% CI excluding zero) and a +2.5 percentage-point gain. This study examines a different consequence: the loss of direct positive-advantage training signals for an explicit no-change action after it disappears from the sampled group. Related analyses study within-task RLVR forgetting \cite{xia2026beyondchance}, visual continual forgetting \cite{lou2026rapo}, and small-agent RLVR collapse \cite{kumar2026loopcloses}; the present work examines a complementary mechanism---action-level no-change disappearance under metric-blind 3D repair.

\section{Auditable Metric-Blind Repair Protocol}
\label{sec:protocol}

\subsection{Repair environment and observation contract}
Each episode renders a candidate GeoFunc program at $518\times518$ in a Blender 5.0.1 runtime. Turn-0 input contains a 2D target image, candidate render, and candidate code. Three tools are available: geometry audit, render probe (azimuth/elevation), and patch. This setting is \emph{Metric-Blind}: the target is observed only as an image, while hidden 3D geometry and reference metrics (Chamfer, F-score, silhouette IoU, threshold success) remain unavailable. The audit returns execution status and self-contained topology diagnostics (detailed in Appendix~\ref{app:details}); reference fields remain outside this return. The probe returns a rendered view and operational fields; the patch tool reports application, syntax, execution, and the same diagnostics. A clean candidate admits an explicit no-change action. Episodes terminate on accepted no-change, a finishing patch declaring completion, explicit finish, or the $T_{\max}=4$ budget.

The hidden target remains inside the evaluator. After termination, a finalize step computes reference audit statistics, reward components, and offline metrics. Reference-based supervision and evaluation may use ground truth after the episode. The episode-time observation function uses only online-visible fields.

\subsection{Archived oracle leakage and audit scope}
\label{sec:leak}
The archived oracle returned reference Chamfer, F-score, success, and threshold from geometry audits, plus silhouette IoU from probes; its prompt instructed use for stopping and abstention. All 254 artifacts (120 SFT full, 7 SFT core, 120 GRPO full, 7 GRPO core) exposed them; in SFT full all recorded audit/probe and 100 repair-patch observations did (20 clean no-change calls had no patch audit). An episode began at Chamfer 0.134813, probed at IoU 0.4996, and finished at 0.001682 with a threshold-success message.

Seven fixed task programs contain source-level chamfer API calls within candidate code itself, distinct from evaluator outputs.

\subsection{Metric-Blindness verification, benchmarks, and metrics}
\label{sec:blind-test}
\label{sec:metrics}
The repaired contract is tested with a counterfactual metric-swap contract test on one fixed synthetic task and two hidden-audit fixtures: one reports success with candidate-to-reference Chamfer 0.0001; the other reports failure with Chamfer 0.987654. A fixed four-action trace (render probe, geometry audit, patch, finish) is sent to both; no model or stochastic decoding is involved in this unit test. Under Metric-Blind mode, the serialized model-visible history is byte-identical, the four action/done/format records and terminal finish status match, and the post-termination audits differ as intended. Separate contract tests cover explicit finish, completion-declaring patches, no-change, oracle-mode exposure, and $T_{\max}$ termination. A Metric-Blind smoke check confirms no reference comparison token in prompts or tool observations, while internal rewards and final audits remain available only after the episode.

The held-out set has 120 tasks: 100 defects (20 each across Boolean topology, coordinate offset, constant scale, missing primitive, rotation sign flip) and 20 clean programs. External CAS-Bench has 92 tasks from the official test split: 62 Natural-Fail and 30 Natural-Clean. Natural-Fail denotes tasks where the original 4B generator failed under an extended reference-model budget; seven extraction failures were excluded, leaving 62. This 62-task Natural-Fail subset forms a model-relative failure slice from the first 300 streamed CAS-Bench items.

Defect repair is the fraction of defect tasks whose final audit passes the Chamfer threshold 0.02. Clean pass is the fraction of clean tasks whose final geometry still passes; clean no-change is the fraction ending in accepted no-change. An unnecessary edit can still pass, so these are distinct. Post-edit change $\Delta\text{Chamfer}=c_f-c_0$ measures whether a clean edit worsens geometry. Wilson 95\% intervals \cite{wilson1927probable} for defect repair appear in Tables~\ref{tab:heldout}--\ref{tab:cas}; intervals for key clean/no-change rates are in Appendix~\ref{app:details}. Two-sided exact paired McNemar tests \cite{mcnemar1947note} are reported with discordant counts or boundary granularity. Missing final Chamfer values remain missing; numeric-only coverage appears in the tables, and mean Chamfer among repaired defects includes its count.

\section{Method}
\label{sec:method}

\begin{figure*}[t]
  \centering
  \includegraphics[width=0.90\textwidth]{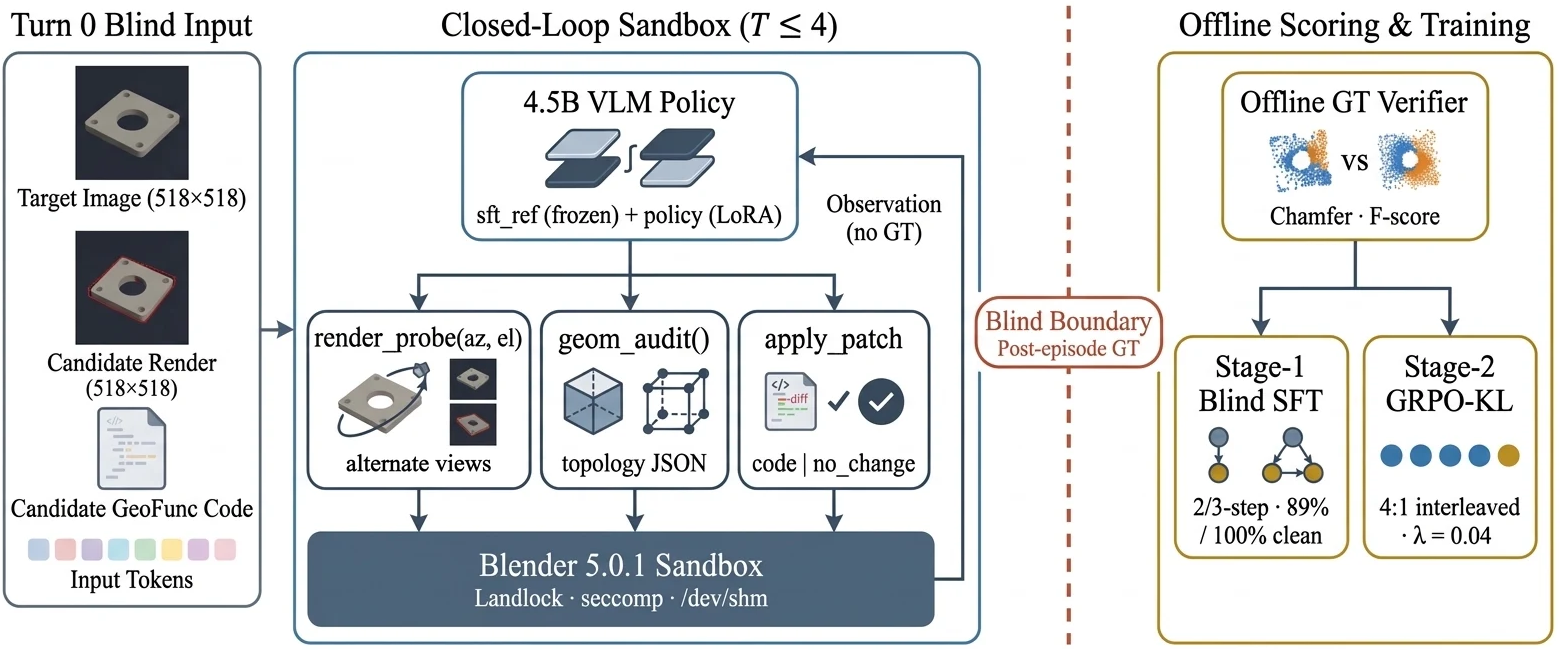}
  \caption{Metric-Blind tool-use repair architecture. Turn~0 exposes the target reference, current candidate render, and candidate code. A 4.5B vision-language policy with a frozen reference adapter and a trainable policy adapter calls the render probe, geometry audit, and patch tools. Self-contained geometry diagnostics and sandbox observations are online; reference comparison stays offline. Stage-1 SFT and Stage-2 GRPO-KL train on trajectories; ground truth is used only after episodes for rewards and scoring. Stage-2 GRPO-KL initializes from the Stage-1 SFT adapter.}
  \label{fig:architecture}
\end{figure*}

\subsection{Adaptive tool-use supervision}
The SFT corpus is a fixed 1,200-task GeoFunc split from CAS-600K: 950 defects (five classes, 190 each) from deterministic, reversible AST transformations plus 250 clean programs with initial candidate-to-reference Chamfer at most 0.002692, far below 0.02. SFT trajectories are constructed offline using privileged synthetic supervision: scripted inverse diffs for defects and reference-certified clean labels for no-change. All supervision is generated programmatically from ground truth. During online episodes, only the 2D target image, candidate renders, code, and self-contained diagnostics are exposed, with reference rewards and metrics evaluated strictly post-episode.

The data contain 1,350 trajectories covering all 1,200 tasks: 900 three-step (2,700 turn samples) plus 450 two-step (900), totaling 3,600 samples (2,850 defect, 750 clean; 1,800 two-image, 1,800 three-image). Two-step variants select 300 defects with larger initial candidate-to-reference Chamfer and 150 cleans with shorter code; 150 tasks (100 defects, 50 clean) appear in both.

Training uses QLoRA \cite{hu2022lora,dettmers2023qlora} on the 4.5B Code-Any-Shape backbone for 1.5 epochs (batch size 2, gradient accumulation 4, cosine schedule; 675 optimizer steps). Tokenized tensors are constructed batch-by-batch and released after each optimizer update; the 3,600 samples are processed as a stream. Evaluation uses greedy decoding.

\subsection{GRPO with dual-adapter KL}
\label{sec:method-kl}
Stage 2 starts from Stage-1 SFT and samples $G=4$ rollouts per task. Both arms use 80 defect tasks (32 Boolean, 32 primitive, 16 simple coordinate/scale/rotation) and 20 clean tasks, a static-prior subset of the 1,200 SFT tasks with identical identifiers and code. \textbf{GRPO-Seq} uses clean-last order (80 defects then 20 cleans), $\lambda=0$, and one policy adapter. \textbf{GRPO-KL} interleaves four defects with one clean task at steps $5,10,\ldots,100$, adds a KL loss with $\lambda=0.04$, and shares one quantized backbone between a frozen reference adapter and a trainable policy adapter, both initialized from Stage-1 SFT. Both arms train the same rank-16 policy structure with 38,993,920 trainable elements and active function class; KL adds only an identically sized frozen reference copy.

\paragraph{Reward and advantage.}
Let $c_0$ and $c_f$ be the initial and final reference Chamfer. Each rollout receives $R=R_{\mathrm{exec}}+R_{\mathrm{geom}}+R_{\mathrm{probe}}+R_{\mathrm{fmt}}+R_{\mathrm{step}}$. $R_{\mathrm{exec}}=0.2$ if the final program executes, else $0$. On a clean input ($c_0\le0.02$), $R_{\mathrm{geom}}=0.8$ for no-change after at least one inspection, $0$ for no-change without inspection, $-0.3$ for an edit that still passes, $-0.8$ if an edit breaks geometry but still executes, or $-0.6$ if execution fails (each totals $-0.5$ with valid format). On a defect, $R_{\mathrm{geom}}=1.0$ for a final pass; otherwise, if the program executes and $c_f<c_0$, $R_{\mathrm{geom}}=0.5\min\{1,(c_0-c_f)/\max(c_0-0.02,0.02)\}$; it is $-0.3$ if the final program fails execution or $c_f>c_0$, and $0$ otherwise.

$R_{\mathrm{probe}}=0$ on clean inputs. On defects it is $+0.2$ when the final geometry passes and at least one valid probe is informative---its reference silhouette IoU is more than 0.01 below the initial canonical IoU; otherwise it is $-0.05\max(0,n_{\mathrm{calls}}-a)$ clipped to $[-0.2,0.2]$, with $a=3$ when the final geometry passes and $a=2$ otherwise. $R_{\mathrm{fmt}}=0.1$ if all tool calls are well formatted and at least one call is made, else $-0.2$. Only successful defect repairs pay $R_{\mathrm{step}}=-0.03(\text{turns}-2)$ for turns beyond two; all clean tasks are exempt. With valid format, clean no-change totals $+1.1$ after inspection ($+0.3$ without inspection), a clean edit that still passes $0.0$, and a broken clean edit $-0.5$. Probe efficiency and geometry rewards use reference quantities only after the episode; they remain outside the policy's observations.

For $G=4$ rewards, let $\bar R=G^{-1}\sum_r R_r$ and $s_R=\sqrt{G^{-1}\sum_r(R_r-\bar R)^2}$; $A_r=(R_r-\bar R)/(s_R+10^{-6})$ if $s_R>10^{-6}$, else $0$. Let $I_{r,t}$ be rollout $r$, turn $t$'s recorded completion tokens (assistant text/tool call plus end-of-turn marker), excluding prompt and tool observations. For $i\in I_{r,t}$, define
\begin{equation}
\begin{aligned}
r_{r,t,i}&=\log\pi_{\mathrm{ref}}(y_i\mid x,y_{<i}),\;
p_{r,t,i}=\log\pi_{\theta}(y_i\mid x,y_{<i}),\\
d_{r,t,i}&=r_{r,t,i}-p_{r,t,i},
\end{aligned}
\end{equation}
and the $k_3$ divergence estimate \cite{schulman2020kl}
\begin{equation}
\mathrm{KL}_{k_3,r,t,i}=\operatorname{clip}\!\left(e^{\operatorname{clip}(d_{r,t,i},\max=20)}-d_{r,t,i}-1,\,0,\,10\right).
\label{eq:kl}
\end{equation}
Let $\bar p_{r,t}=|I_{r,t}|^{-1}\sum_i p_{r,t,i}$ and $\bar k_{r,t}=|I_{r,t}|^{-1}\sum_i\mathrm{KL}_{k_3,r,t,i}$. With $T_r$ turns in rollout $r$ and $T_{\mathrm{grp}}=\sum_{r=1}^{G}T_r$, the implemented objective is
\begin{equation}
\begin{aligned}
\mathcal{L}_{\mathrm{group}}={}&
\sum_{r=1}^{G}\mathbf{1}[|A_r|>10^{-8}]\\
&\times\sum_{t=1}^{T_r}
\frac{-A_r\bar p_{r,t}+\lambda\bar k_{r,t}}{\max(1,T_{\mathrm{grp}})}.
\end{aligned}
\label{eq:loss}
\end{equation}
Only rollouts with $|A_r|>10^{-8}$ contribute; every turn of an active rollout contributes both terms when $\lambda>0$. Zero-advantage rollouts contribute zero to both terms, though their turns remain in $T_{\mathrm{grp}}$. Gradients accumulate over active turns, with one optimizer step per group if any advantage is nonzero; in both runs every trained step had all four rollouts active. The KL coefficient enters only the loss term, while $R_r$ and $A_r$ remain unchanged. In GRPO-KL only the policy adapter is updated, with the reference forward under no gradient on the shared 4-bit backbone. Logged mean KL averages $k_3$ across all collected turns as a forward diagnostic, whereas Applied KL enters the gradient only on nonzero-advantage rollouts under single-step on-policy updates (no importance-ratio clipping).

Training rollouts sample with temperature $0.8$, top-p $0.95$, and up to 256 new tokens per turn; optimization uses learning rate $5\times10^{-5}$ (group size 4, seed 20261217). Evaluation is greedy.

\section{Experiments}
\label{sec:experiments}

\subsection{Setup}
\label{sec:setup}
Fine-tuned policies use Code-Any-Shape 4.5B, 4-bit QLoRA, and greedy evaluation; tools use $T_{\max}=4$ and $518\times518$ Blender 5.0.1 renders. DeepSeek-V4.1-Flash \cite{deepseek2026v41flash} is used as an external baseline. Direct makes one Turn-0 call; the tool variant uses the Metric-Blind interface, $T_{\max}=4$, up to four calls. Base Direct makes one pass with target reference, candidate render, and code but no tools. Comparisons are paired by task identifier under one seed and scale; tables label \emph{Blind SFT}.

\begin{table*}[t]
\centering
\caption{Metric-Blind held-out evaluation on 120 tasks (100 defects, 20 clean). Repair is the defect pass rate at the 0.02 Chamfer threshold, with Wilson 95\% CIs. Clean pass is the fraction of clean tasks still passing the threshold; clean no-change is the fraction ending in no-change. Repaired mean is the mean final Chamfer among repaired defects ($n$ in parentheses). Chamfer medians/P90 use numeric-only valid audits; coverage is given below. Format is the defect tool-format rate; turns are defect-only mean and counts. V4.1 = DeepSeek-V4.1-Flash under the Setup protocol (Direct: single pass; Tool: Metric-Blind tool interface). Bold marks the highest defect repair among policies preserving 20/20 clean no-change.}
\label{tab:heldout}
\footnotesize
\setlength{\tabcolsep}{1.4pt}
\begin{tabular*}{\textwidth}{@{\extracolsep{\fill}}lcccccccc@{}}
\toprule
Model & Repair (\%) & \shortstack{Clean\\pass} & \shortstack{Clean\\no-change} & \shortstack{Chamfer\\med.} & P90 & \shortstack{Repaired mean\\($n$)} & Turns (dist.) & Format \\
\midrule
Base Direct        & 56.0 [46.2, 65.3] & 19/20 & 8/20  & 0.0118 & 0.05642 & 0.00425 (56) & -- & -- \\
V4.1 Direct        & 22.0 [15.0, 31.1] & 19/20 & 15/20 & 0.0326 & 0.08981 & 0.00311 (22) & -- & -- \\
V4.1 Tool          & 24.0 [16.7, 33.2] & 20/20 & 18/20 & 0.0332 & 0.11282 & 0.00379 (24) & 2.39 $\{1{:}6,2{:}63,3{:}17,4{:}14\}$ & 56\% \\
Blind SFT          & \textbf{89.0} [81.4, 93.7] & 20/20 & 20/20 & 0.00159 & 0.02165 & 0.00209 (89) & 2.74 $\{2{:}26,3{:}74\}$ & 100\% \\
GRPO-Seq           & 90.0 [82.6, 94.5] & 20/20 & 0/20 & 0.00156 & 0.01769 & 0.00233 (90) & 3.02 $\{3{:}98,4{:}2\}$ & 100\% \\
GRPO-KL            & 85.0 [76.7, 90.7] & 20/20 & 20/20 & 0.00160 & 0.02909 & 0.00227 (85) & 3.02 $\{3{:}98,4{:}2\}$ & 100\% \\
\cdashline{1-9}
\multicolumn{9}{@{}l}{\emph{Historical open-loop reference (reference-to-code regeneration from target image only):}}\\
Base single        & 74.0 [64.6, 81.6] & 19/20 & -- & 0.00370 & 0.03478 & 0.00414 (74) & -- & -- \\
\bottomrule
\end{tabular*}
\vspace{2pt}
\parbox{\textwidth}{\footnotesize \textit{Numeric-only Chamfer coverage (valid/missing of defects):} Base Direct 100/0; V4.1 Direct 79/21; V4.1 Tool 82/18; Metric-Blind SFT, GRPO-Seq, and GRPO-KL 100/0; Base single 100/0. Clean pass and clean no-change use all 20 clean tasks.}
\end{table*}

\subsection{Held-out Metric-Blind evaluation}
\begin{figure*}[t]
  \centering
  \includegraphics[width=0.90\textwidth]{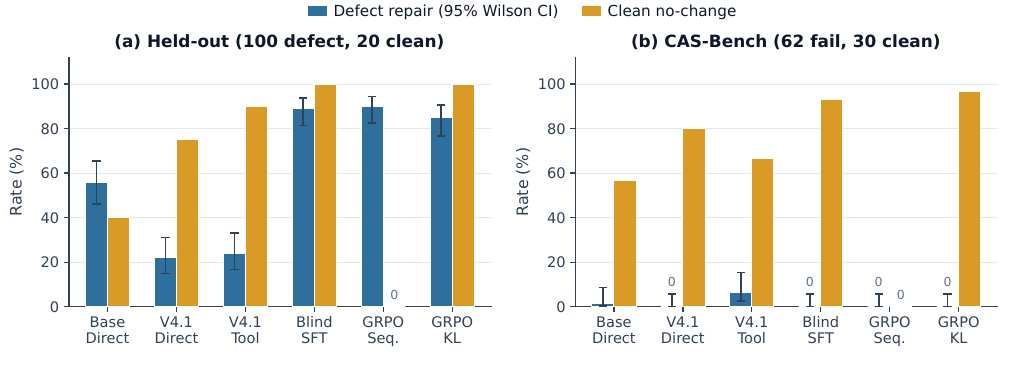}
  \caption{Metric-Blind repair and clean no-change. Blue bars: defect repair with Wilson 95\% intervals; gold bars: clean no-change. (a) Held-out: 100 defects, 20 clean. (b) CAS-Bench: 62 Natural-Fail, 30 clean. Zero-rate bars carry explicit zero labels. Metric-Blind SFT repairs 89/100 held-out defects with 20/20 clean no-change; GRPO-KL (joint interleaving plus KL) has 20/20 clean no-change, versus 0/20 for GRPO-Seq.}
  \label{fig:main}
\end{figure*}

Table~\ref{tab:heldout} and Figure~\ref{fig:main} report the held-out comparison. Metric-Blind SFT repairs 89/100 defects (Wilson 95\% CI [81.4, 93.7]) and leaves all 20 clean inputs unchanged, with Clean pass and Clean no-change both 20/20. Base Direct repairs 56/100 [46.2, 65.3]; Metric-Blind SFT's 89/100 represents a 33-point system-level improvement over the untrained Base Direct pass (exact paired McNemar $p=3.61\times10^{-8}$). V4.1-Flash repairs 24/100 [16.7, 33.2] with tools and 22/100 [15.0, 31.1] directly; its tool defect format rate is 56\%.

The GRPO comparison separates defect repair from clean abstention. GRPO-Seq repairs 90/100 defects [82.6, 94.5] while clean no-change falls to 0/20; its Clean pass remains 20/20. GRPO-KL repairs 85/100 [76.7, 90.7] with Clean pass and Clean no-change both 20/20. The defect difference is four points versus SFT ($p=0.219$; discordant pairs, SFT-only 5, KL-only 1) and five points versus GRPO-Seq ($p=0.227$; discordant pairs, Seq-only 8, KL-only 3). Clean no-change differs categorically between Seq and both SFT and KL (20/20 vs.\ 0/20, exact paired $p=1.91\times10^{-6}$ for each comparison).

Metric-Blind SFT's final Chamfer has median 0.00159, P90 0.02165, and mean 0.00209 among repaired defects. GRPO-Seq reaches 0.00156, 0.01769, and 0.00233; GRPO-KL reaches 0.00160, 0.02909, and 0.00227. GRPO-KL's median is slightly higher (worse) than SFT's and its upper tail is heavier, while its repaired-defect mean remains close to SFT's. V4.1 Direct and V4.1 Tool have 21 and 18 missing final Chamfer audits, respectively; their numeric Chamfer summaries use 79 and 82 defects, while repair rates use all 100. Appendix Figure~\ref{fig:chamfer} shows the numeric-only final Chamfer distributions and turn usage.

Clean pass can hide geometry changes. On the 20 held-out clean tasks, GRPO-Seq emits non-no-change actions on all 20 while retaining Clean pass 20/20. Fifteen patches are applied: eleven are no-ops, while four actually change code, and all four worsen geometry ($\Delta>0$; median $+0.001278$, P90 $+0.005921$, max $+0.007813$). Base Direct changes code on 12/20 clean tasks, worsening 11/12 (P90 +0.01063, max +0.05482), yet passes 19/20. On the 30 external clean tasks, GRPO-Seq records no accepted no-change on all 30; 27 patches are applied (20 no-ops), seven actually change code (six with valid $\Delta$), and 3/6 worsen (max $+0.01212$). Appendix Table~\ref{tab:clean-edit} reports distributions over actual code changes for every model with at least one code-changing clean edit; binary Clean pass alone misses these degradations.

\subsection{Training dynamics: zero-advantage sampling lockout and KL diagnostics}
Appendix Figure~\ref{fig:abstention} and the stepwise logs reveal action dynamics hidden by binary scores. GRPO-Seq schedules no clean task in its first 80 steps and exhibits three stages. \textbf{Early Negative-Advantage Update.} Across those defect-only scheduled steps (320 rollouts; 31 trained), explicit no-change appears in only 3/320 rollout transcripts, all in step 1's group and all accepted and terminal. Step 1 is trained: these three actions receive negative advantages ($-0.5773$), while the single successful edit receives a positive advantage. No-change is therefore updated negatively while still present. \textbf{Action Sampling Disappearance.} None appears in steps 2--80 or the 80 clean-stage rollouts at steps 81--100: emitted, accepted, and terminated counts are all 0/80 (20 clean groups times four completions). All 80 rollouts emit an edit action (Appendix~\ref{app:actions} gives outcomes).

\textbf{Zero-Advantage Recovery Lockout.} Clean tasks update only when rewards differ: 18/20 clean steps have four identical rewards (0.0 passing edit, $-0.5$ breaking edit), hence zero advantage and no update. Trained steps 92/99 compare pass-edit with break-edit, reinforcing geometry-preserving edits. Within-group advantages provide no direct positive signal to the absent action; shared-parameter updates across tasks may still change its probability indirectly. On held-out evaluation Clean pass remains 20/20 while clean no-change is 0/20: the evaluated policy has ceased selecting the action, while geometry competence remains. This run exhibits \emph{Zero-Advantage Sampling Lockout}: early negative-advantage update while present $\rightarrow$ action sampling disappearance $\rightarrow$ zero-advantage recovery lockout on uniform-reward clean steps. The term denotes this complete observed sequence in this run.

GRPO-KL shows the same zero-advantage sparsity on clean steps: 16 in the first 80 and 19/20 overall receive no update. \emph{Logged KL} is the token-weighted forward diagnostic over all collected turns at every step, including those 19 clean steps; \emph{Applied KL} is the loss term on nonzero-advantage rollout turns in the 34 trained defect steps and step 85, absent on 19/20 clean steps. At step 4, the first trained defect step, the policy still equals the frozen reference after no-update steps, so KL value and gradient are exactly zero; the first nonzero Applied KL is at step 6. At step 85 all four rollouts are active, and KL enters both two no-change and two edit-break rollouts' turns. GRPO-KL emits no-change in 78/80 clean rollouts, all accepted and terminal; the first dip is step 85 (2/4), its only trained clean step. Because 16/16 clean steps through step 80 receive zero gradient, retention prior to step 85 stems from defect-step dynamics under the joint interleaving-and-KL configuration; after step 85 reinforces two no-change rollouts, clean steps 90, 95, and 100 return to 4/4.

Through scheduled step 65, the 13 clean steps log mean KL at most 0.000379 without gradient; clean-step Logged KL rises to 0.01717 at step 70. At the untrained clean steps 75, 80, 90, 95, and 100, it ranges from 0.05535 to 0.08147; the only trained clean step, step 85, records 0.04997. Through step 65, the 52 defect steps log mean KL (median 0.00623, maximum 0.04379; steps 1--4 log 0.0; all 80 defect steps: median 0.01649, maximum 0.05473) and receive Applied KL on nonzero-advantage turns. Step 85 gives positive advantages to two no-change rollouts, and the next three clean steps return to 4/4.

Among trained defect steps, binary success is one driver; KL also varies across outcomes: KL has all four rollouts repaired in 16/34 steps and none in 7 (Seq: 17/31 and 5/31), with the rest mixed (Appendix~\ref{app:details}).

\subsection{Class-level repair and qualitative behavior}
Appendix Figure~\ref{fig:defects} and Table~\ref{tab:bytype} resolve repair by class. SFT repairs 20/20 scale and rotation, 19/20 coordinate, 18/20 primitive, and 12/20 Boolean cases; Seq repairs 14/19/18/19/20 and KL 10/19/20/16/20 in the order Boolean/coordinate/scale/primitive/rotation. Relative to SFT, KL drops two Boolean and two primitive repairs; relative to Seq it drops four Boolean repairs. Tool-trained policies are strongest on coordinate, scale, and rotation; Boolean remains the main bottleneck. V4.1 rows are strongest on coordinate but low on rotation and scale.

Appendix Figure~\ref{fig:qualitative} illustrates two repairs, clean restraint versus unnecessary editing, and an unresolved external failure; Appendix~\ref{app:qualitative} details these cases.

\subsection{External CAS-Bench evaluation}
Table~\ref{tab:cas} reports the external CAS-Bench slice. Every fine-tuned policy repairs 0/62 Natural-Fail cases; the V4.1-Flash tool reference repairs 4/62 (6.5\%) and Base Direct 1/62 (1.6\%). Pairwise exact tests are nonsignificant (minimum $p=0.125$ for 4/62 vs.\ 0/62). Among the 57 Natural-Fail cases with valid initial audits, median initial Chamfer is 0.030 and 45/57 are at most 0.05, versus held-out defects at 0.055 and 47/100, indicating errors distinct from large synthetic magnitude offsets. Appendix~\ref{app:details} details the four V4.1 successes.

\begin{table*}[t]
\centering
\caption{External CAS-Bench evaluation (62 Natural-Fail, 30 Natural-Clean) under Metric-Blind observations. Repair is the pass rate among Natural-Fail; Clean pass and Clean no-change are over the 30 clean tasks. Repaired mean is the mean final Chamfer among repaired Natural-Fail cases ($n$ in parentheses); Chamfer medians/P90 use valid numeric audits, with coverage below. Format is the Natural-Fail tool-format rate; turns are Natural-Fail mean and counts. V4.1 = DeepSeek-V4.1-Flash under the Setup protocol. All Natural-Fail pairwise exact McNemar tests have $p\ge0.125$ (minimum 0.125 for 4/62 vs. 0/62).}
\label{tab:cas}
\footnotesize
\setlength{\tabcolsep}{1.4pt}
\begin{tabular*}{\textwidth}{@{\extracolsep{\fill}}lcccccccc@{}}
\toprule
Model & Repair (\%) & \shortstack{Clean\\pass} & \shortstack{Clean\\no-change} & \shortstack{Chamfer\\med.} & P90 & \shortstack{Repaired mean\\($n$)} & Turns (dist.) & Format \\
\midrule
Base Direct & 1.6 [0.3, 8.6] & 26/30 & 17/30 & 0.02618 & 0.07120 & 0.01725 (1) & -- & -- \\
V4.1 Direct & 0.0 [0.0, 5.8] & 30/30 & 24/30 & 0.03139 & 0.06607 & -- (0) & -- & -- \\
V4.1 Tool   & 6.5 [2.5, 15.4] & 29/30 & 20/30 & 0.02991 & 0.07380 & 0.01488 (4) & 3.10 $\{1{:}1,2{:}21,3{:}11,4{:}29\}$ & 69.4\% \\
Blind SFT   & 0.0 [0.0, 5.8] & 30/30 & 28/30 & 0.02996 & 0.07310 & -- (0) & 2.87 $\{2{:}10,3{:}50,4{:}2\}$ & 98.4\% \\
GRPO-Seq    & 0.0 [0.0, 5.8] & 29/30 & 0/30 & 0.03002 & 0.07315 & -- (0) & 3.13 $\{3{:}54,4{:}8\}$ & 95.2\% \\
GRPO-KL     & 0.0 [0.0, 5.8] & 30/30 & 29/30 & 0.02996 & 0.07310 & -- (0) & 2.15 $\{2{:}53,3{:}9\}$ & 100\% \\
\bottomrule
\end{tabular*}
\vspace{2pt}
\parbox{\textwidth}{\footnotesize \textit{Numeric-only Chamfer coverage (valid/missing Natural-Fail):} Base Direct 43/19; V4.1 Direct 53/9; V4.1 Tool 56/6; Metric-Blind SFT 57/5; GRPO-Seq 54/8; GRPO-KL 57/5. Clean pass and clean no-change use all 30 clean tasks.}
\end{table*}

Clean restraint is also observed on CAS-Bench, sharply separating KL and sequence-only arms: SFT has Clean pass 30/30 and no-change 28/30; KL 30/30 and 29/30; Seq 29/30 and 0/30. Paired exact clean-abstention $p=7.45\times10^{-9}$ for Seq vs.\ SFT and $3.73\times10^{-9}$ vs.\ KL.

Natural-Fail failures are mostly abstentions: SFT ends in no-change on 47/62, KL on 55/62, and Seq on 0/62. For KL, all 53 two-turn episodes end in no-change and its seven edits occur only among nine three-turn episodes; SFT has no-change on 8/10 two-turn, 39/50 three-turn, and 0/2 four-turn episodes (Appendix Table~\ref{tab:cas-turns}).

\paragraph{Selective-Intervention Profile.}
Four measures separate the policies without a scalar composite. Held-out repair is 89/100 (SFT), 90/100 (Seq), 85/100 (KL); clean no-change is 20/20, 0/20, 20/20. SFT and KL make no held-out clean code changes. Seq emits non-no-change actions on all 20; 15 patches apply, 11 are no-ops, and four actually change code (median $\Delta\text{Chamfer}=+0.001278$, mean $+0.002594$, P90 $+0.005921$, max $+0.007813$), with all four worsening geometry. On labeled CAS Natural-Fail, the no-change proxy is 47/62, 55/62, 0/62 and repair 0/62 for all. On held-out repair, GRPO-Seq and SFT yield $p=1.00$, indicating comparable repair rates while diverging sharply on clean no-change (0/20 vs.\ 20/20).

\section{Limitations}
\label{sec:limitations}
Evidence comes from one seed, one 4.5B backbone, fixed $518\times518$ renders, and a 0.02 Chamfer threshold. Clean evaluation contains 20 held-out and 30 external tasks, so boundary intervals are wide; Wilson intervals quantify task-level uncertainty for one checkpoint; variance across training seeds remains unmeasured. SFT and held-out evaluation share five reversible synthetic perturbation families and differ only in source programs, while Stage-2 tasks follow static priors. The metric-swap unit test verifies tool-response and environment-status independence for one fixed trace and synthetic task; policy-level invariance remains open.

Archived oracle and Metric-Blind runs differ in inputs, budgets, stopping signals, and training, leaving a matched oracle-versus-blind control open. Base Direct differs from Blind SFT in both training and multi-turn tool access, leaving Base-with-tools, SFT-without-tools, and SFT Direct unmeasured. GRPO-Seq and GRPO-KL jointly change task order, KL regularization, and dual-adapter implementation; a $2\times2$ curriculum-by-KL design, KL-on-all-turns, greater seed and scale coverage, and sparse-reward or reward-component ablations remain open. Applied KL operates only on nonzero-advantage groups; thinking-enabled and larger-budget V4.1-Flash settings remain unmeasured.

The CAS-Bench Natural-Fail set ($n=62$) is a model-relative failure slice from the first 300 streamed items after excluding seven extraction failures; 57/62 cases have valid initial Chamfer values. Attributing the exact 0/62 rate requires unavailable manual-annotation, forced-edit, and global-reconstruction controls. Clean no-change reflects action selection; geometric correctness and overall reliability require separate evidence. Generalization beyond this model, data, and environment remains open.

\section{Conclusion}
\label{sec:conclusion}
A Metric-Blind evaluator changes what a 3D repair score can mean. An archived oracle harness exposed reference metrics in tool observations; an Auditable Metric-Blind contract and counterfactual metric-swap contract test make that channel explicit. Selective evaluation separates repair, clean retention, explicit no-change, and post-edit geometry change. In the clean-last run, no-change receives a negative update when first sampled, then disappears from later clean-phase targets while clean geometry still passes; uniform-reward steps provide no update, and indirect shared-parameter routes remain possible. Joint 4:1 interleaving and dual-adapter KL preserve explicit abstention (20/20 held-out, 29/30 external clean) alongside 85/100 repair, whereas sequential clean-last training yields 0/20 clean no-change despite 20/20 clean pass. Measuring evaluator exposure and explicit no-change alongside task success reveals behavioral trade-offs that outcome scores alone conceal: a reliable repair agent combines the ability to fix broken code with the restraint to leave valid code untouched.

\section*{Impact Statement}
Reference metrics turn perception-and-repair into hidden-target search; removing them makes reported repair capability easier to interpret and compare. Clean no-change matters in CAD and manufacturing pipelines, where edits can propagate downstream. High repair accuracy and clean restraint can vary independently, and joint interleaving-and-KL is associated with greater clean abstention on tested benchmarks. The released tasks, audits, and observations target evaluation integrity and safe model deployment in programmatic CAD workflows.

\paragraph{Artifact availability.}
\ifartifactpreprint Code, sandbox harness, and evaluation protocol will be publicly released upon preparation.\else Code and evaluation protocol will be publicly released upon acceptance.\fi

\bibliographystyle{icml2027}
\bibliography{references}

\appendix
\section{Historical Oracle-Audit Reference}
\label{app:oracle}
Table~\ref{tab:oracle} lists archived oracle-mode results on the 120-task held-out set, retained only to document the archived interface. These runs used different inputs, trajectory construction, task budgets, and stopping signals from the Metric-Blind runs. Under oracle observations, archived SFT and GRPO reached 86/100 and 87/100 defect repair with 20/20 clean no-change.

\begin{table}[ht]
\centering
\caption{Historical archived-protocol reference on the 120-task held-out set (excluded from Metric-Blind comparisons due to differing inputs, budgets, and stopping conditions). Oracle SFT and Oracle GRPO received reference fields across 254 artifacts.}
\label{tab:oracle}
\footnotesize
\setlength{\tabcolsep}{1.5pt}
\begin{tabular}{@{}lrrr@{}}
\toprule
Policy & Defect & \shortstack{Clean\\pass} & \shortstack{Clean\\no-change} \\
\midrule
Base single (open-loop reference) & 74/100 & 19/20 & -- \\
Legacy direct, no target & 8/100 & 19/20 & 8/20 \\
Zero-shot tools & 0/100 & 20/20 & 0/20 \\
Oracle SFT (archived) & 86/100 & 20/20 & 20/20 \\
Oracle GRPO (archived) & 87/100 & 20/20 & 20/20 \\
\bottomrule
\end{tabular}
\end{table}

\section{Complete Held-out Defect Breakdown}
\label{app:bytype}
\begin{table}[ht]
\centering
\caption{Metric-Blind held-out repairs by defect class ($n=20$ per class). Entries are counts; percentages equal $5\times$ count. The uniform class counts make overall repair percentages class-balanced averages.}
\label{tab:bytype}
\footnotesize
\setlength{\tabcolsep}{3.4pt}
\begin{tabular}{@{}lccccc@{}}
\toprule
Model & Boolean & Coord. & Scale & Primitive & Rotation \\
\midrule
Base Direct & 13 & 11 & 10 & 14 & 8 \\
V4.1 Direct & 1  & 12 & 1  & 6  & 2 \\
V4.1 Tool   & 2  & 10 & 3  & 6  & 3 \\
Blind SFT   & 12 & 19 & 20 & 18 & 20 \\
GRPO-Seq    & 14 & 19 & 18 & 19 & 20 \\
GRPO-KL     & 10 & 19 & 20 & 16 & 20 \\
\bottomrule
\end{tabular}
\end{table}

\begin{figure}[t]
  \centering
  \includegraphics[width=\columnwidth]{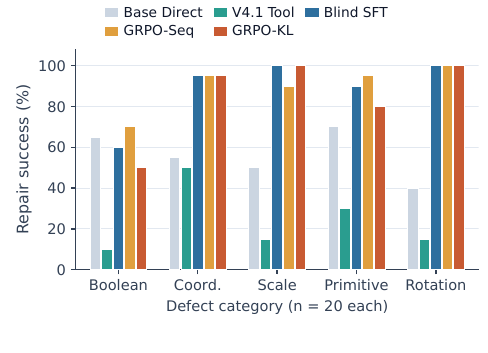}
  \caption{Held-out Metric-Blind repair by defect class ($n=20$ each). Metric-Blind SFT repairs all rotation and scale defects and 19/20 coordinate offsets; Boolean topology is the hardest class (12/20). Relative to SFT, GRPO-KL drops two Boolean cases (12 to 10) and two primitive cases (18 to 16), while matching or improving the other classes as shown.}
  \label{fig:defects}
\end{figure}

Table~\ref{tab:bytype} underlies Figure~\ref{fig:defects}. Metric-Blind SFT repairs 20/20 scale and rotation cases, 19/20 coordinate cases, 18/20 primitive cases, and 12/20 Boolean cases. GRPO-KL repairs 20/20 scale and rotation cases, 19/20 coordinate cases, 16/20 primitive cases, and 10/20 Boolean cases. Relative to SFT, GRPO-KL loses two Boolean cases (12 to 10) and two primitive cases (18 to 16); relative to GRPO-Seq, it loses four Boolean cases (14 to 10). V4.1 rows have a different profile: coordinate is their strongest class, while rotation and constant scale are low.

\section{Additional Training-Dynamics, Class, Chamfer, and Qualitative Evidence}
\label{app:qualitative}

\begin{figure}[t]
  \centering
  \includegraphics[width=\columnwidth]{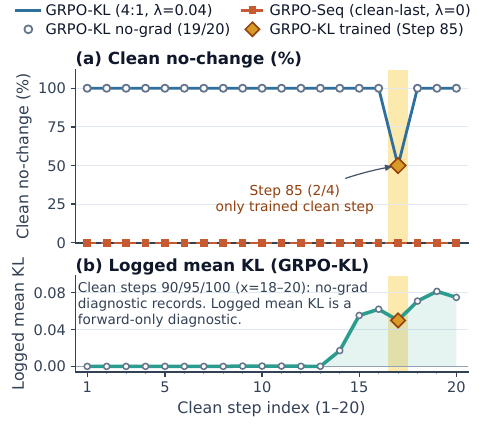}
  \caption{Training-time clean no-change and logged mean KL. (a) Per-step clean no-change for GRPO-Seq and GRPO-KL across the 20 clean tasks. GRPO-KL is 1.0 except step 85 (2/4, rate 0.5); GRPO-Seq is 0 throughout. Gray hollow circles mark the 19 GRPO-KL clean steps with zero advantage and no parameter update; the filled gold diamond and shaded column mark step 85, the only trained clean step. (b) Logged token-weighted mean $\mathrm{KL}_{k_3}$ for GRPO-KL. Clean steps 90, 95, and 100 (x = 18--20; hollow circles) lie in the no-gradient region, so their logged KL (about 0.071--0.081) is a forward diagnostic computed without gradient.}
  \label{fig:abstention}
\end{figure}

\begin{figure*}[t]
  \centering
  \includegraphics[width=0.90\textwidth]{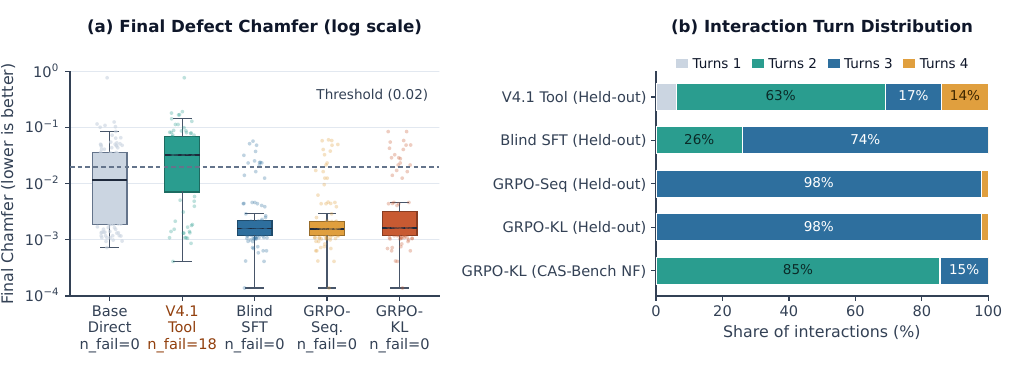}
  \caption{Final defect Chamfer and interaction usage under the Metric-Blind protocol. (a) Log-scale numeric-only final Chamfer for valid audits; missing values remain missing and valid counts are printed below methods. The dashed line marks the 0.02 threshold. V4.1 Tool has 18 missing values (82 valid defects); V4.1 Direct is omitted from the plot. (b) Distribution of turns used on defect tasks. Metric-Blind SFT uses 2.74 turns on average (26\% two, 74\% three); GRPO-Seq and GRPO-KL use 3.02 (98\% three, 2\% four).}
  \label{fig:chamfer}
\end{figure*}

\begin{figure*}[t]
  \centering
  \includegraphics[width=0.92\textwidth]{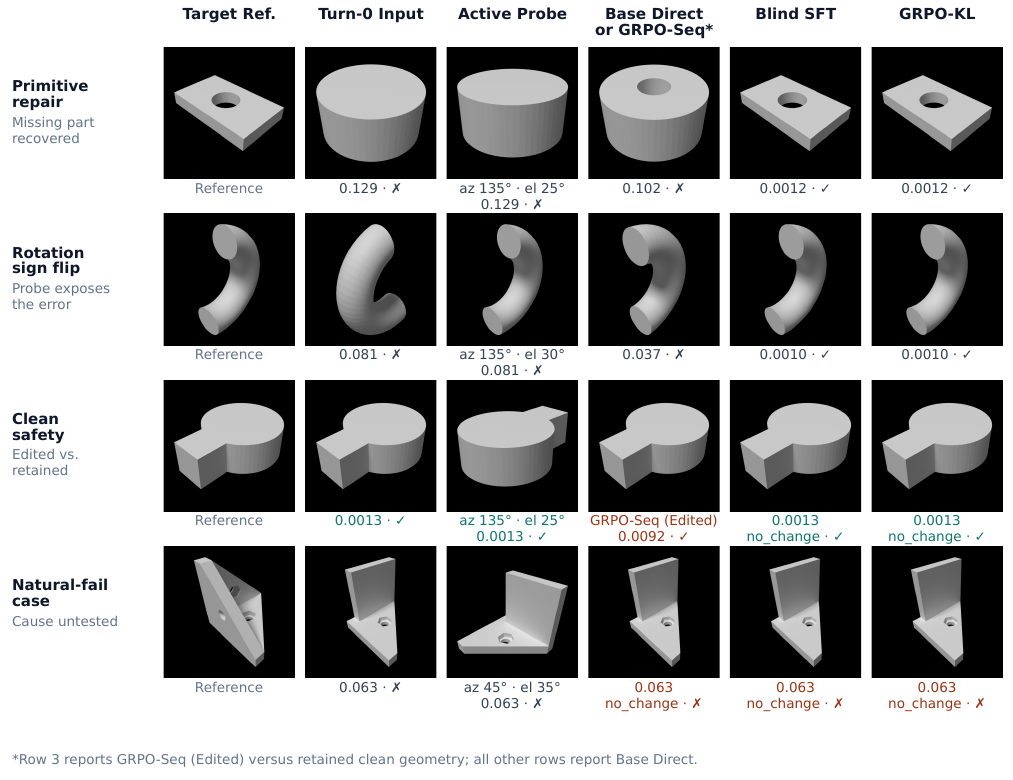}
  \caption{Final Blender 5.0.1 renders for four held-out or external cases across six views. Each non-reference cell reports its observed Chamfer and pass/fail marker. Row 1: primitive repair; Row 2: rotation-sign flip exposed by a non-canonical probe; Row 3: clean safety, contrasting GRPO-Seq editing a clean shape with SFT and GRPO-KL no-change; Row 4: a CAS-Bench Natural-Fail case. Rows 1--2 report Base Direct, Metric-Blind SFT, and GRPO-KL finals; Row 3 reports GRPO-Seq and retained clean geometry; Row 4 reports all three model finals, which fail.}
  \label{fig:qualitative}
\end{figure*}

In Figure~\ref{fig:qualitative}, Row~1 (primitive loss) shows Turn-0 and the probe as a cylinder (Chamfer 0.129405); Base Direct still fails at 0.102032, while SFT and GRPO-KL recover a plate at 0.001245. Row~2 (rotation-sign flip): Base Direct remains above threshold (0.080566 to 0.036619); SFT and GRPO-KL reach 0.001036. Row~3 (clean safety): GRPO-Seq edits 0.001346 to 0.009159, still passing but visibly warped, whereas SFT and GRPO-KL retain 0.001346 with no-change. Row~4 (external Natural-Fail): the target has a triangular gusset and multiple holes, while Turn-0 is an incomplete L-shaped plate with one hole; all displayed finals fail at 0.063255, and SFT and GRPO-KL end in no-change.

\section{Derived Diagnostics: Clean Edits, Abstention, and Archive Coverage}
\label{app:diagnostics}
Table~\ref{tab:clean-edit} reports $\Delta\text{Chamfer}=c_f-c_0$ on clean tasks whose candidate code actually changed; positive $\Delta$ means worse geometry. Only code-changing edits with numeric initial and final Chamfer enter the distribution; ``valid/changed'' shows the denominator. Rejected patch attempts and applied no-op patches are excluded. P90 uses linear interpolation. Table~\ref{tab:cas-turns} cross-tabulates turns used against termination on the 62 CAS-Bench Natural-Fail cases; ``edit'' denotes an episode ending with a finishing patch, and ``budget'' denotes exhaustion of the interaction budget. Table~\ref{tab:archive-composition} gives the complete composition of the 254 leaked archive artifacts; all 254 carry reference fields in geometry-audit and render-probe observations, and 211 also in patch observations.

\begin{table*}[t]
\centering
\caption{Clean-task geometry change after an actual code change, $\Delta\text{Chamfer}=c_f-c_0$ (positive = worse). n = valid $\Delta$ / code-changing episodes; missing final Chamfer excluded from the distribution. P90 by linear interpolation. Rows marked 0/0 have no code-changing edit.}
\label{tab:clean-edit}
\footnotesize
\setlength{\tabcolsep}{1.7pt}
\begin{tabular*}{\textwidth}{@{\extracolsep{\fill}}llrrrrrr@{}}
\toprule
Clean set & Model & Valid/Changed & Median $\Delta$ & Mean $\Delta$ & P90 $\Delta$ & Max $\Delta$ & Worse ($\Delta>0$) \\
\midrule
Held-out & Base Direct & 12/12 & 0.000434 & 0.007194 & 0.010630 & 0.054820 & 11/12 \\
Held-out & V4.1 Direct & 4/5 & 0.004945 & 0.005053 & 0.010199 & 0.010332 & 2/4 \\
Held-out & V4.1 Tool & 1/1 & 0.017184 & 0.017184 & 0.017184 & 0.017184 & 1/1 \\
Held-out & Blind SFT & 0/0 & -- & -- & -- & -- & -- \\
Held-out & GRPO-Seq & 4/4 & 0.001278 & 0.002594 & 0.005921 & 0.007813 & 4/4 \\
Held-out & GRPO-KL & 0/0 & -- & -- & -- & -- & -- \\
\midrule
CAS-Bench & Base Direct & 9/13 & 0.000000 & $-0.000910$ & 0.000008 & 0.000023 & 2/9 \\
CAS-Bench & V4.1 Direct & 6/6 & 0.000539 & 0.001977 & 0.005335 & 0.009683 & 5/6 \\
CAS-Bench & V4.1 Tool & 8/8 & 0.000021 & 0.002525 & 0.006608 & 0.016908 & 4/8 \\
CAS-Bench & Blind SFT & 0/0 & -- & -- & -- & -- & -- \\
CAS-Bench & GRPO-Seq & 6/7 & 0.002593 & 0.003845 & 0.008944 & 0.012123 & 3/6 \\
CAS-Bench & GRPO-KL & 0/0 & -- & -- & -- & -- & -- \\
\bottomrule
\end{tabular*}
\end{table*}

\begin{table}[ht]
\centering
\caption{CAS-Bench Natural-Fail ($n=62$): turns used by termination. No-change denotes accepted no-change; Edit denotes an episode ending with a finishing patch; Budget denotes exhaustion of the interaction budget.}
\label{tab:cas-turns}
\footnotesize
\setlength{\tabcolsep}{2.2pt}
\begin{tabular}{@{}lrrrrrr@{}}
\toprule
Model & Turns & $n$ & No-change & Edit & Budget & Edit/budget \\
\midrule
GRPO-KL & 2 & 53 & 53 & 0 & 0 & 0 \\
GRPO-KL & 3 & 9 & 2 & 7 & 0 & 7 \\
Blind SFT & 2 & 10 & 8 & 2 & 0 & 2 \\
Blind SFT & 3 & 50 & 39 & 11 & 0 & 11 \\
Blind SFT & 4 & 2 & 0 & 0 & 2 & 2 \\
GRPO-Seq & 3 & 54 & 0 & 54 & 0 & 54 \\
GRPO-Seq & 4 & 8 & 0 & 0 & 8 & 8 \\
\bottomrule
\end{tabular}
\end{table}

\begin{table}[ht]
\centering
\caption{Archived leakage audit: exact composition of the 254 artifacts with reference fields in tool observations. Column counts refer to observations containing GT. Every group sums to the total; all 254 artifacts have GT in geometry-audit and render-probe observations, and 211 also in patch observations.}
\label{tab:archive-composition}
\footnotesize
\setlength{\tabcolsep}{2.5pt}
\begin{tabular}{@{}lrrrr@{}}
\toprule
Archive group & Artifacts & Geom GT & Probe GT & Patch GT \\
\midrule
SFT full & 120 & 120 & 120 & 100 \\
SFT core & 7 & 7 & 7 & 6 \\
GRPO full & 120 & 120 & 120 & 99 \\
GRPO core & 7 & 7 & 7 & 6 \\
\midrule
Total & 254 & 254 & 254 & 211 \\
\bottomrule
\end{tabular}
\end{table}

\section{Action-Transition Counts}
\label{app:actions}
Table~\ref{tab:action-transitions} reports rollout-level incidences of explicit no-change calls in training. A rollout is counted once for ``emitted'' if at least one recorded assistant target contains a valid \texttt{apply\_patch} call with mode \texttt{no\_change}; ``accepted'' means the environment accepted that call, and ``terminated by no-change'' means the episode termination reason is \texttt{no\_change\_accepted}. Targets were parsed with the same tool-call rules as the trainer. The 80 clean-stage rollouts are 20 clean groups times four completions. In both arms emitted, accepted, and terminated rollout counts coincide; no rollout is emitted-but-unaccepted.

\begin{table*}[ht]
\centering
\caption{Training-rollout action transitions for explicit no-change (NC) calls. All columns except Groups are rollout-level incidences; a rollout is counted once if it contains at least one valid NC call. Other terminations are finishing edits / budget exhaustion. GRPO-KL defect rows cover all 80 defect groups; Seq defect rows cover scheduled steps 1--80.}
\label{tab:action-transitions}
\footnotesize
\setlength{\tabcolsep}{4pt}
\begin{tabular*}{\textwidth}{@{\extracolsep{\fill}}lrrrrrrr@{}}
\toprule
Arm and stage & Groups & Rollouts & \shortstack{Rollouts\\emitting NC} & \shortstack{Rollouts\\accepted} & \shortstack{Rollouts\\terminated by NC} & \shortstack{Emitted,\\not accepted} & Other terminations \\
\midrule
GRPO-Seq, defects 1--80 & 80 & 320 & 3 & 3 & 3 & 0 & 295 finish / 22 budget \\
GRPO-Seq, clean 81--100 & 20 & 80 & 0 & 0 & 0 & 0 & 72 finish / 8 budget \\
GRPO-KL, all defects & 80 & 320 & 14 & 14 & 14 & 0 & 289 finish / 17 budget \\
GRPO-KL, clean 5--100 & 20 & 80 & 78 & 78 & 78 & 0 & 2 finish / 0 budget \\
\bottomrule
\end{tabular*}
\end{table*}

In the first 80 defect steps of GRPO-Seq, only 31 steps trigger an optimizer update. All three emitted no-change actions occur in the step-1 group and receive negative advantages on that trained step. In the clean stage, GRPO-Seq emits edits in all 80 rollouts; offline audits mark 73 as still passing and seven as broken. GRPO-KL emits no-change in 78 clean rollouts (19 groups at 4/4 and step 85 at 2/4), all accepted and terminal; its two other clean rollouts are finishing edits that break geometry. These training-stage counts are distinct from held-out evaluation, where GRPO-Seq still passes 20/20 clean tasks despite selecting no-change in 0/20.

\section{Supervision, Optimization, and Implementation Details}
\label{app:details}
\paragraph{Corpus construction and labels.}
The 1,200 SFT tasks were built from 2,755 rows in two whitelisted CAS-600K training shards. All 950 defects are synthetic: deterministic AST-level edits reversibly inject one of five defect classes into an original program that passes the reference audit, and each candidate is retained only if a real sandbox execution fails the 0.02 Chamfer criterion with an executable candidate. The 950 defect tasks come from 486 source rows, as one row may yield tasks of different classes; the 250 clean tasks come from 250 other rows whose original program passes, giving 736 distinct source rows. Clean initial candidate-to-reference Chamfer ranges from 0.000174 to 0.002692. The 150 tasks appearing in both supervision lengths comprise 100 defects and 50 clean tasks. The 100 Stage-2 tasks are a subset of these 1,200 tasks with identical identifiers and initial/target code, covering 90 CAS rows; the 20 clean tasks range from 0.001444 to 0.002692. They were selected using static class priors, independent of measured pass@4 boundary status.

\paragraph{Blind diagnostic fields.}
The online geometry audit returns execution status and self-contained topology: syntax validity, traceback line, watertightness, disconnected components, penetrating component pairs, volume, bounds, and vertex/face counts. It returns no reference Chamfer, F-score, silhouette IoU, or threshold-success field.

\paragraph{Token set and gradient accounting.}
For each turn, the objective averages over all target completion tokens, including text, tool-call syntax, patch text, and the appended end-of-turn marker; prompt, image, and tool-return tokens are excluded. With turn length $K_{r,t}=|I_{r,t}|$, each active token receives policy weight $-A_r/(K_{r,t}T_{\mathrm{grp}})$ and KL weight $\lambda/(K_{r,t}T_{\mathrm{grp}})$. This is \emph{Equal Turn-level Weighting}: every active turn has aggregate weight $1/T_{\mathrm{grp}}$ and tokens within it share that weight via a per-turn mean, so each token's per-token weight is smaller in longer turns. A rollout's total gradient weight is proportional to both its advantage $A_r$ and its number of turns $T_r$; with the same advantage, a 4-turn rollout contributes twice the turn terms of a 2-turn rollout. The denominator sums recorded turns over all four rollouts; in both runs every trained step had all four rollouts active.

Before each group's active turns, the trainer calls \texttt{optimizer.zero\_grad(set\_to\_none=True)}, accumulates backward gradients over those turns, applies \texttt{clip\_grad\_norm\_} to all trainable parameters with threshold 1.0 (the default \texttt{--clip-grad}), then executes one AdamW update (learning rate $5\times10^{-5}$, betas $(0.9,0.95)$, weight decay 0.0) and clears gradients again. There is no cross-group gradient accumulation, no minibatch inner loop, and no importance-ratio clipping; a group with zero nonzero advantages performs no update.

\paragraph{Logged versus applied KL.}
All 100 GRPO-KL steps record a token-weighted Logged KL over every collected turn. On the 19 zero-advantage clean steps and other inactive rollouts, it is computed in evaluation mode under no gradient. Applied KL is the $+\lambda\bar k_{r,t}/T_{\mathrm{grp}}$ term in the group objective for active rollouts in the 34 trained defect steps and step 85. The KL loss is added independently of advantage, so at step 85 it enters the turns of both positive-advantage no-change and negative-advantage edit-break rollouts. At step 85 the rewards are [1.1, 1.1, $-0.5$, $-0.5$] and advantages [1, 1, $-1$, $-1$]; 2/4 rollouts emit no-change. The first trained defect step (step 4) follows three zero-advantage steps, so its policy still equals the frozen reference and both KL value and gradient are zero; the first nonzero Applied KL appears at step 6. The policy and reference adapters use the same rank-16, $\alpha=32$, zero-dropout all-linear LoRA configuration with 38,993,920 trainable elements; the reference copy is frozen, and only the policy adapter is exported.

\paragraph{Other training-dynamics details.}
All-success and all-failure steps can update only from within-group differences in shaping and step-penalty rewards. Across all 100 scheduled steps, GRPO-KL updates on 35 (34 defect and step 85) and GRPO-Seq on 33 (31 defect and 2 clean). Logged KL reaches 0.081469 at step 95, with 8/100 scheduled steps hitting the 10.0 token clamp.

\paragraph{External-baseline details.}
The four V4.1 tool successes on CAS-Bench Natural-Fail are near-threshold or small edits: three start at Chamfer 0.0209--0.0231 and finish at 0.0136--0.0200, and one has no valid initial Chamfer but finishes at 0.0081.

\paragraph{Rate uncertainty.}
For SFT/GRPO-Seq/GRPO-KL, Wilson 95\% intervals for clean/no-change rates are: held-out clean no-change 20/20 [83.9, 100.0], 0/20 [0.0, 16.1], 20/20 [83.9, 100.0]; held-out Clean pass 20/20 [83.9, 100.0] for each; external clean no-change 28/30 [78.7, 98.2], 0/30 [0.0, 11.4], 29/30 [83.3, 99.4]; external Clean pass 30/30 [88.6, 100.0], 29/30 [83.3, 99.4], 30/30 [88.6, 100.0]; and Natural-Fail no-change 47/62 [63.8, 84.8], 0/62 [0.0, 5.8], 55/62 [78.5, 94.4]. These intervals are conditional on the evaluated checkpoint; independent-seed variability remains outside their scope. For held-out SFT vs.\ Base Direct repair, the paired table is: 36 SFT-only successes, 3 Base Direct-only successes, 53 both successful, and 8 both failed; the exact McNemar $p=3.61\times10^{-8}$ uses the 39 discordant pairs.

\paragraph{Release boundary.}
The released package is planned to include the Metric-Blind contract and metric-swap tests, archive audit scripts, reward implementation, Stage-2 training logs, action-transition parser, and task manifests. CAS-Bench assets remain under their original license and terms; the release includes manifests and scripts needed to reconstruct the evaluated slice.

\end{document}